\documentclass[10pt,letterpaper,journal]{IEEEtran}
\usepackage[letterpaper,hmargin=1.03in,top=1in,bottom=1.10in,includehead,headheight=10pt,headsep=6pt]{geometry}
\usepackage[T1]{fontenc}
\usepackage{amsmath,amssymb,bm}
\usepackage{graphicx,booktabs,array,multirow}
\newcolumntype{L}[1]{>{\raggedright\arraybackslash}p{#1}}
\usepackage{xcolor}
\graphicspath{{figures/}{./}}
\usepackage{url}
\usepackage{cite}
\usepackage{microtype}
\usepackage{placeins,needspace}
\usepackage{float}
\usepackage{flushend}
\usepackage{listings}
\definecolor{navy}{RGB}{27,59,91}
\definecolor{teal}{RGB}{0,118,122}
\definecolor{lightblue}{RGB}{235,242,249}
\definecolor{lightteal}{RGB}{233,245,242}

\newcommand{\seg}{\texttt{[SEG]}}
\newcommand{\ind}{\mathbf{1}}
\newcommand{\NA}{\textemdash}
\usepackage[hidelinks]{hyperref}

\begin{document}
\title{TunnelWeave: Semantic-Spatial Vision--Language Coupling for Prompt-Free Grounding and Reporting of Tunnel Defects}
\author{Xiaoyang~Xing, Zhihui~Men, Sebastian~Stichel, Zhuocheng~Yu, Yuejian~Chen,~\IEEEmembership{Member,~IEEE,} Kai~Zhou, Asoke~K.~Nandi,~\IEEEmembership{Life~Fellow,~IEEE,} Jinsong~Zhou, and~Dao~Gong\thanks{This work was supported in part by the National Natural Science Foundation of China under Grant 52375115 and in part by the Shanghai Leading Talent Program of Eastern Talent Plan under Grant QNKJ2025010. \textit{(Corresponding authors: Dao Gong and Zhihui Men.)}}\thanks{Xiaoyang Xing, Zhihui Men, Zhuocheng Yu, Kai Zhou, Jinsong Zhou, and Dao Gong are with the Shanghai Key Laboratory of Rail Infrastructure Durability and System Safety, Tongji University, Shanghai 201804, China, and also with the College of Transportation, Tongji University, Shanghai 201804, China (e-mail: augustusper@tongji.edu.cn; 2512172@tongji.edu.cn; gongdao@tongji.edu.cn).}\thanks{Zhihui Men and Sebastian Stichel are with the Department of Engineering Mechanics, KTH Royal Institute of Technology, Teknikringen 8, SE-100 44 Stockholm, Sweden.}\thanks{Asoke K. Nandi is with the Department of Electronic and Electrical Engineering, Brunel University of London, Uxbridge UB8 3PH, U.K. (e-mail: asoke.nandi@brunel.ac.uk).}\thanks{Yuejian Chen is with the Department of Mechanical Engineering, University of Manitoba, Winnipeg, MB R3T 5V6, Canada.}}
\markboth{TunnelWeave Preprint}{Xing \MakeLowercase{\textit{et al.}}: TunnelWeave}
\maketitle

\begin{abstract}
Ensuring the structural integrity and operational safety of railway transit networks demands autonomous tunnel inspection systems capable of jointly recognizing co-occurring defects, delineating their pixel-level spatial extent, and generating verifiable, evidence-grounded engineering reports. Harsh illumination and varying lining materials make structural cracks difficult to distinguish from construction joints. Heterogeneous defects often overlap, while scarce field examples and fragmented annotations limit supervision. We present \textbf{TunnelWeave}, a unified vision--language framework for autonomous thirteen-category tunnel inspection. Its \textbf{Coordinate-Aware Semantic--Spatial Coupling} module aligns Segment Anything Model 2.1 spatial features with visual tokens and injects the aligned features before Qwen3.5-9B language processing. Shared fixed-vocabulary class queries drive prompt-free multi-label recognition and dense mask prediction. An instruction-conditioned reporting pathway links structured findings to predicted regions and records out-of-vocabulary observations for human review. We consolidated and manually refined pixel-level annotations across \textbf{8,889} infrastructure images and constructed \textbf{TunnelInstruct} with \textbf{1,740} expert-verified structured instruction--response pairs. Category-specific validity maps and primary-target weighting support joint training across annotation types. TunnelWeave achieves \textbf{91.57\%} recognition macro-F1 across eleven validation categories and \textbf{53.52\%} mean presence-gated intersection over union on fully annotated positive image--category pairs (both best among the state-of-the-art methods evaluated). Without field-specific fine-tuning or threshold recalibration, the same model attains \textbf{81.86\%} macro-averaged F1 across seven categories on \textbf{134} images collected in operating tunnels. In a separate evaluation, \textbf{99.61\%} of image-level reports satisfy the reporting schema and \textbf{89.45\%} pass blinded expert review for visual factuality.

\end{abstract}

\begin{figure}[!ht]
\centering
\includegraphics[width=\columnwidth]{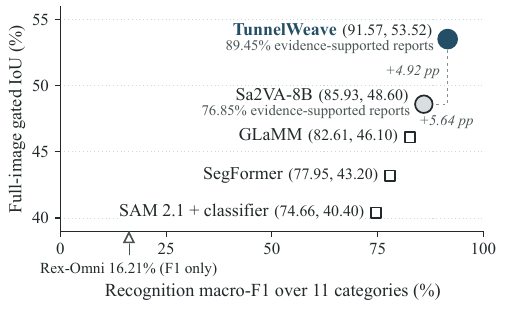}
\caption{\rmfamily Validation recognition and localization (Table~\ref{tab:classes}). Circle area gives the evidence-supported report rate (Table~\ref{tab:structured-descriptions}). The triangle marks Rex-Omni's recognition score.}
\label{fig:validation-overview}
\end{figure}

\section{Introduction}
Maintaining railway tunnels requires evidence about both the identity and the extent of visible damage~\cite{xue2026survey,tack}. When a crew revisits a lining segment, the report must distinguish which defect was seen, where it extended, and what evidence supported the original assessment. An autonomous inspection system must \textbf{identify} co-occurring defects, \textbf{delineate} their boundaries, and \textbf{articulate} what the image supports. Recent work connects defect segmentation and inspection reporting~\cite{qin2024vittds,ye2026tunnel,qi2025damage}. A category label gives no measure of extent, and a mask alone cannot explain why a surface feature warrants attention. A fluent report can also introduce defects or attributes absent from the image~\cite{bai2024hallucination}.

Four conditions shape this task in operating tunnels. \textbf{Visual ambiguity and domain shift.} Moisture, uneven illumination, and changes in lining material alter the appearance of cracks and joints~\cite{li2024ttt,tack}. An inverted fastener is recognizable from its orientation relative to its mount. \textbf{Morphology and co-occurrence.} A hairline crack, diffuse seepage, and a small fitting require different spatial detail. The edges of a wet patch are often indistinct, while a few pixels can span the entire width of a crack. Spalling can expose corroded reinforcement within the same cavity. \textbf{Data scarcity and fragmented supervision.} Repeated visits produce more views of common lining conditions. A crew can photograph a fractured fastener or an intrusive object only when it encounters one along an accessible route. Public datasets cover different structures and supply full-image masks, regional annotations, or image labels~\cite{tack,dacl,rfdd}. \textbf{Auditability and unfamiliar findings.} An engineer needs to locate the evidence for each claim, distinguish visible damage from uncertain consequences, and review findings outside the defect vocabulary.

On the three shared validation categories, bridge-trained DACL-SegFormer~\cite{dacl} achieves 50.65\% recognition macro-F1 and in-domain SegFormer~\cite{segformer} achieves 68.40\% (Section~\ref{sec:validation}). Damage LMM adds language-based interpretation~\cite{qi2025damage}. In referring segmentation, LISA and Sa2VA use an instruction to specify the target and pass language-model states to a mask decoder~\cite{lisa,sa2va}. Whole-frame inspection also requires selecting the targets and retaining enough local geometry to delineate them.

We introduce \textbf{TunnelWeave}, a vision--language framework for prompt-free multi-defect recognition, pixel grounding, and auditable reporting. Its four contributions are as follows.
\begin{enumerate}
\item \textbf{Unified prompt-free inspection.} Shared queries for thirteen fixed categories drive presence prediction and overlapping masks. A separate reporting pass links descriptions to mask identifiers and geometry. This lets an engineer trace a region-level claim to the pixels assigned to that finding.
\item \textbf{Pre-LM coordinate-aware semantic--spatial coupling.} Cross-attention uses normalized image coordinates to align high-resolution segmentation features with visual tokens $Z$. Feeding the aligned tokens $\widetilde Z$ into the language model improves overall gated IoU by 6.20 percentage points over the ablation without these tokens (Table~\ref{tab:ablations}).
\item \textbf{Thirteen-class taxonomy and heterogeneous supervision.} We harmonize and manually refine annotations for 8,889 images spanning lining deterioration, fastener and support faults, and intrusive objects. Category-specific validity maps $V_c$ and primary-target weights combine regional and full-image mask supervision. The same model learns to describe visible evidence from 1,740 expert-reviewed \emph{TunnelInstruct} instruction--response pairs.
\item \textbf{Auditable reporting and field transfer.} Region reports identify the supporting mask, while open observations record unfamiliar findings for review. Image-level reports achieve 99.61\% schema validity and 89.45\% expert-verified visual factuality. Without scene-specific tuning, the model reaches 81.86\% macro-F1 over seven categories in 134 operating-tunnel images. Fig.~\ref{fig:validation-overview} compares validation recognition and localization alongside report factuality.
\end{enumerate}
Code and training-data access links are available at \url{https://github.com/xingxiaoyang-888/Tunnel-Weave}.

\section{Related Work}
\subsection{Vision-Based Infrastructure Defect Perception}
Tunnel inspection has progressed from image screening to multicategory detection and boundary delineation~\cite{feng2024twostep,zhou2023context,qin2024vittds}. Semi-supervised learning, self-training, and active sampling reduce annotation costs~\cite{comixpl,nguyen2025,gao2026dual}. Transfer across lining materials and lighting conditions remains challenging~\cite{li2024ttt,tack}. TACK covers tunnel linings, dacl10k covers bridges, and RFDD covers fasteners~\cite{tack,dacl,rfdd}. Combining these sources requires tracking which pixels were reviewed for each defect category.

\subsection{Multimodal Models for Inspection and Anomaly Grounding}
Visual instruction tuning~\cite{llava} supports tunnel damage descriptions in Damage LMM~\cite{qi2025damage} and industrial anomaly localization in AnomalyGPT~\cite{anomalygpt}. DefectTwin integrates railway inspection with a digital twin~\cite{defecttwin}, while retrieval-augmented agents consult maintenance standards~\cite{yu2026agents}. Recent work in \emph{IEEE Transactions on Multimedia} grounds language through word- and sentence-level attention, region-bound query prototypes, and visual position prompts~\cite{pan2026cmanet,li2025binding,tang2026position}. TunnelMIND links masks to structured defect entities~\cite{tunnelmind}. For inspection reports, each claim about a defect's location still needs visible support.

\begin{figure*}[!t]
\centering
\includegraphics[width=\textwidth,trim=0bp 10bp 0bp 24bp,clip]{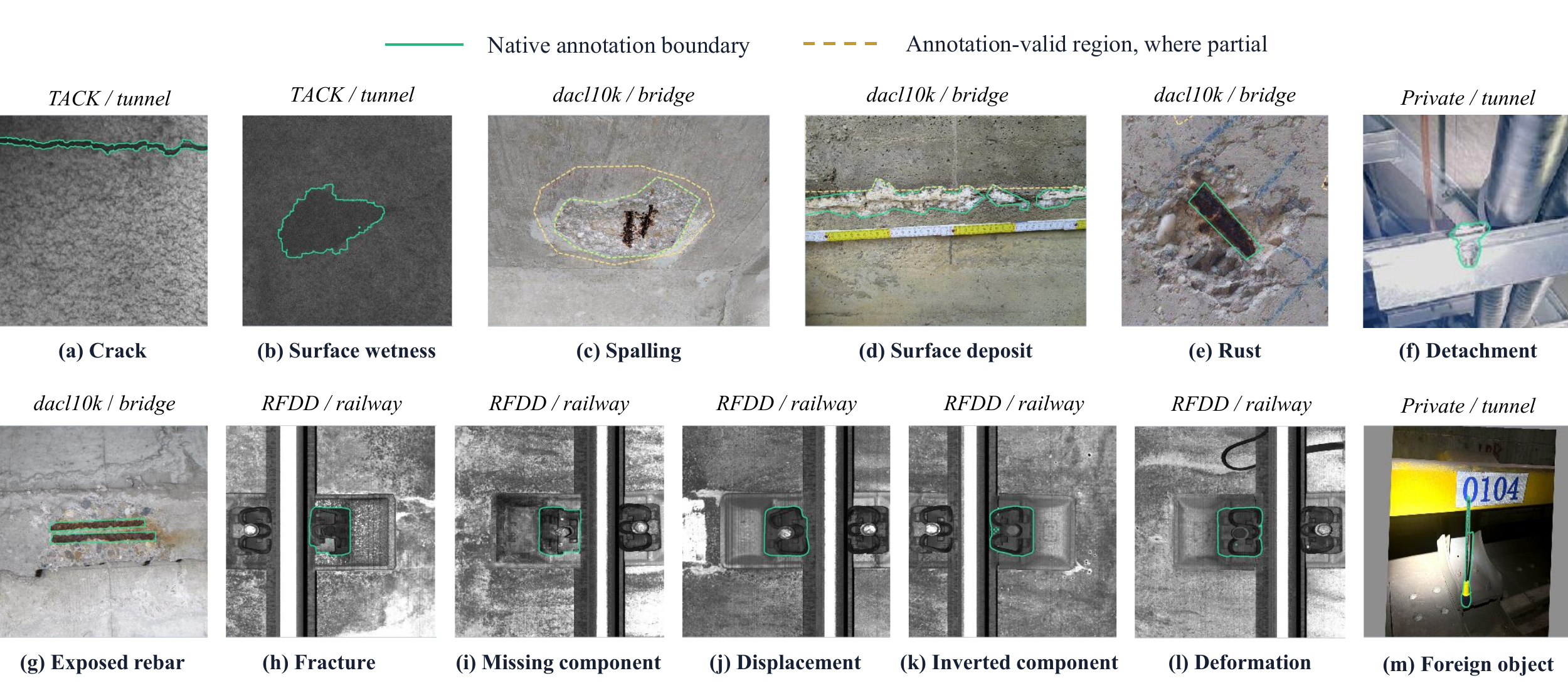}
\caption{\rmfamily Representative examples of the thirteen defect categories. Green contours indicate annotated target boundaries; yellow dashed contours indicate annotation-valid regions where applicable. Examples span tunnel surfaces and related infrastructure components and show annotations rather than model predictions.}
\label{fig:taxonomy-atlas}
\end{figure*}

\subsection{Language-Guided Pixel-Level Segmentation}
SAM and SAM~2 segment spatially prompted targets~\cite{sam,sam2}. LAVT fuses a referring expression into the visual encoder~\cite{lavt}. LISA and PixelLM decode masks for reasoning targets~\cite{lisa,pixellm}, GLaMM grounds generated phrases~\cite{glamm}, and Sa2VA uses instruction tokens to prompt mask decoding~\cite{sa2va}. AG-VAS aligns semantic anchors with pixel features for anomaly segmentation~\cite{agvas}. TunnelWeave supplies coordinate-aligned spatial features before language reasoning. The same thirteen queries predict presence and overlapping masks in every image. A separate reporting pass links each region description to its mask identifier.

\section{Dataset Construction}
\label{sec:data}
We harmonized 8,889 infrastructure images into a thirteen-category segmentation corpus. Our team supplemented and manually refined the pixel annotations, retaining the area labeled for each image--category pair. TunnelInstruct complements these masks with structured descriptions of visible evidence and the assessments it supports.

\begin{figure}[!t]
\centering
\setlength{\fboxsep}{0pt}
\setlength{\fboxrule}{0.35pt}
\fcolorbox{black!25}{white}{\includegraphics[width=\dimexpr\columnwidth-2\fboxrule\relax,trim=21bp 71bp 420bp 76bp,clip]{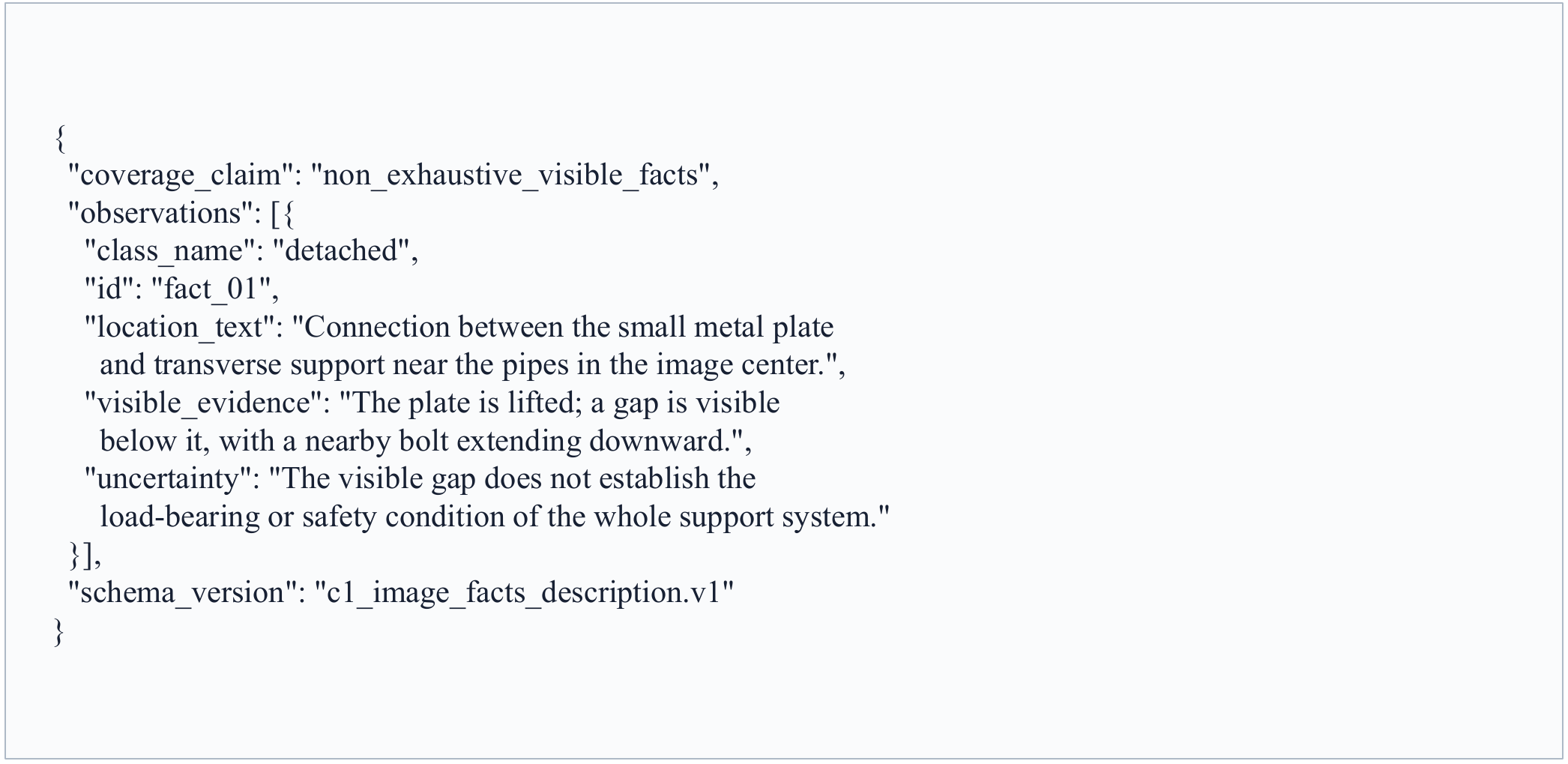}}
\caption{\rmfamily Structured reference annotation for tunnel training image 000042. The record locates a detached plate, describes the visible gap at its support, and records the limits of the assessment. The field values are translated from Chinese.}
\label{fig:json}
\end{figure}

\begin{figure*}[!t]
\centering
\includegraphics[width=.98\textwidth,trim=3bp 60bp 7bp 36bp,clip]{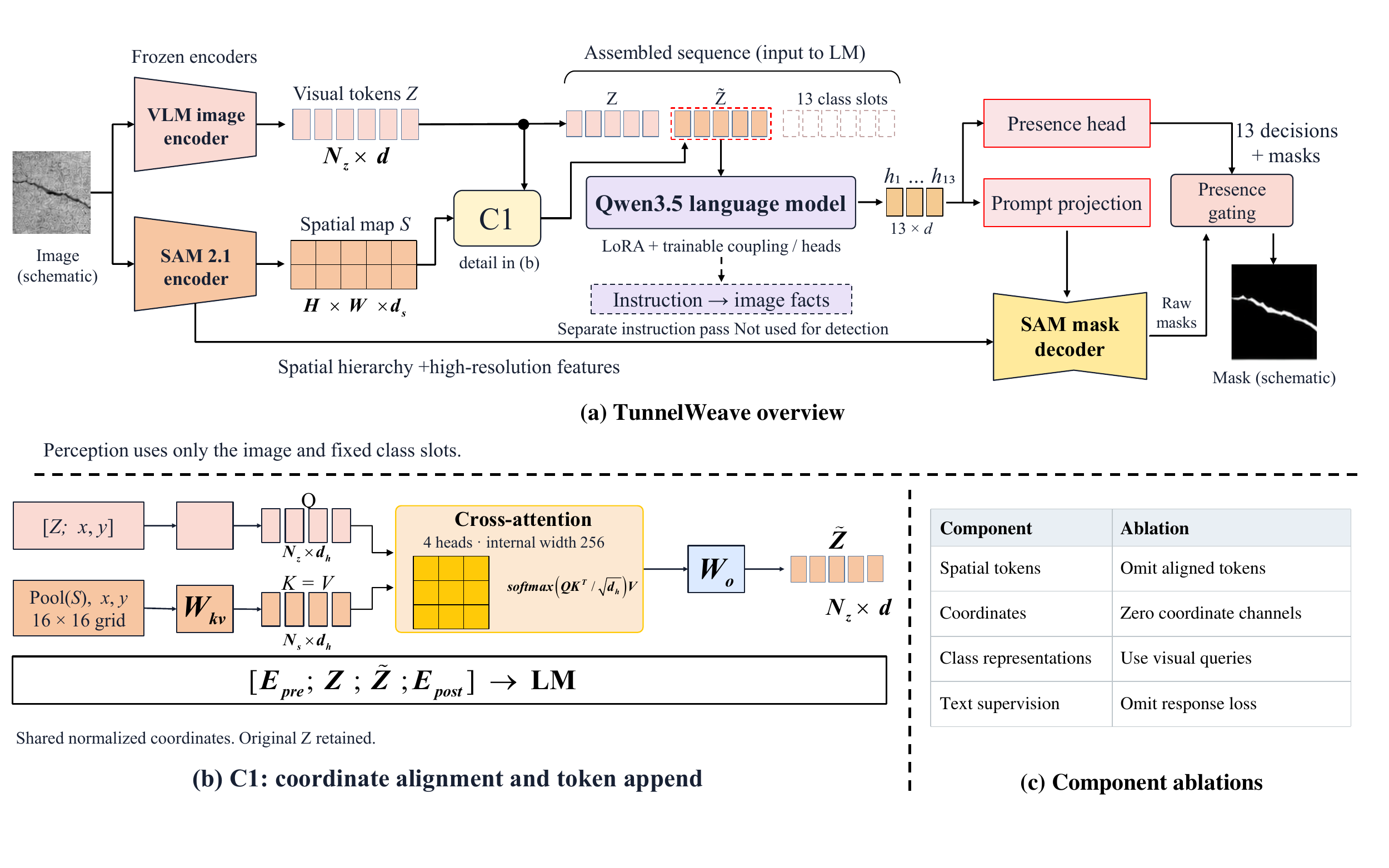}
\caption{\rmfamily TunnelWeave architecture. (a) The language model receives visual tokens and aligned spatial tokens. Its class representations drive the presence head and mask decoder. The segmentation encoder also supplies features directly to the decoder. Presence gates are applied at inference. A separate instruction-conditioned pass produces descriptions. (b) The aligned tokens $\widetilde{Z}$ follow the original visual tokens $Z$ in the input sequence. (c) Components varied in the ablation study. The input and mask illustrations are AI-assisted schematics.}
\label{fig:architecture}
\end{figure*}

\subsection{Pixel-Level Segmentation Dataset}
TACK labels cracks, leaching, and water infiltration on tunnel linings~\cite{tack}. The Complex Tunnel Crack Dataset (CTCD) focuses on cracks~\cite{luo2025crasam}, and the Railway Fastener Defect Dataset (RFDD) distinguishes five fastener faults~\cite{rfdd}. Our taxonomy covers a wider range of inspection targets than any of these three benchmarks. Its thirteen classes comprise six surface conditions (crack, surface wetness, spalling, surface deposit, rust, and exposed rebar), six component faults (fracture, missing component, displacement, inverted installation, deformation, and detachment), and intrusive foreign objects.

The corpus also draws on dacl10k bridge imagery~\cite{dacl}, the Water Leakage dataset~\cite{waterleakage2020}, and our own tunnel photographs. Revisiting an accessible tunnel section can add views of a wet lining. A fractured fastener or intrusive object enters the collection only if the team encounters one along its route.

Some source records label a category throughout the frame. Others delineate a defect only within a region of interest (ROI). The validity map $V_c$ excludes unassessed pixels outside that ROI. Overlapping defects retain separate masks (Fig.~\ref{fig:taxonomy-atlas}).

\subsection{Visual Instruction Dataset}
TunnelInstruct contains 1,740 instruction--response pairs on 1,725 unique images. Each record pairs an inspection image and an instruction with a structured response. Its \texttt{context} identifies the scene and component, its \texttt{evidence} records visible features and locations, and its \texttt{assessment} interprets those observations and their limits.

We retained the provenance of the AI-assisted reference responses. Domain experts reviewed all 1,740 final descriptions. Fig.~\ref{fig:json} shows how a visible gap beneath a support plate informs the assessment. These records supervise language generation alongside the available labels and masks.

The datasets are available at \href{https://huggingface.co/datasets/augustusper/TunnelWeave-Segmentation}{TunnelWeave-Segmentation} and \href{https://huggingface.co/datasets/augustusper/TunnelInstruct}{TunnelInstruct}.


\section{Method}
\subsection{Overall Architecture}
\setlength{\abovedisplayskip}{6pt plus 2pt minus 2pt}
\setlength{\belowdisplayskip}{6pt plus 2pt minus 2pt}
\setlength{\abovedisplayshortskip}{1pt plus 2pt minus 1pt}
\setlength{\belowdisplayshortskip}{4pt plus 2pt minus 1pt}

Qwen3.5-9B~\cite{qwen35} and SAM 2.1 Hiera-L~\cite{sam2} encode the same image $I\in\mathbb{R}^{H\times W\times3}$ (Fig.~\ref{fig:architecture}). For each category $c$ in the thirteen-category vocabulary $\mathcal{C}$, TunnelWeave predicts a presence probability $p_c$ and a mask probability map $P_c$. Independent outputs admit overlapping defects. A separate reporting pass shares both encoders, the coupling module, and the language model.

\subsection{Coordinate-Aware Semantic--Spatial Coupling}
A fastener's orientation is defined relative to its mount. A dark line's path across the lining helps distinguish a crack from a joint. We align the two visual grids before language processing so these relationships can inform the category decision. Let $Z\in\mathbb{R}^{N\times d}$ denote the vision--language encoder's visual tokens. The segmentation encoder supplies a spatial map $S$ and higher-resolution features $\mathcal{F}$. Pooling and flattening $S$ gives $\bar{S}$. We assign normalized coordinates $U_v$ and $U_s$ to the respective grids.

We concatenate features with their coordinates before cross-attention, giving
\begin{align}
A_v&=\phi_v([Z\Vert U_v]),\qquad
A_s=\phi_s([\bar{S}\Vert U_s]),\\
\widetilde{Z}&=\phi_o\!\left(\operatorname{MHA}(A_v,A_s,A_s)\right),
\end{align}
where $\phi_v$, $\phi_s$, and $\phi_o$ are learned projections. Each visual token queries $\bar{S}$ to produce an aligned token in $\widetilde{Z}\in\mathbb{R}^{N\times d}$. Normalized coordinates place both grids in a common image frame.

The language model receives both the original and aligned tokens in the sequence
\begin{equation}
X=[E_{\mathrm{pre}};\,Z;\,\widetilde{Z};\,E_{\mathrm{post}}],
\end{equation}
where $E_{\mathrm{pre}}$ and $E_{\mathrm{post}}$ are surrounding text embeddings. Each aligned token inherits its visual token's positional indices. Self-attention can thus use scene context from $Z$ and geometry from $\widetilde{Z}$ when forming each class state. The decoder also receives $S$ and the higher-resolution features $\mathcal{F}$ for boundary reconstruction.

\subsection{Recognition, Segmentation, and Structured Description}
\noindent\textbf{Class-wise perception.}
Each image uses the same thirteen category labels, each followed by a \seg{} token. The corresponding hidden state $h_c$ drives the shared presence head and a projected mask prompt,
\begin{equation}
p_c=\sigma(w_p^{\mathsf T}h_c+b_p),\qquad
q_c=g_{\mathrm{mask}}(h_c),
\end{equation}
\begin{equation}
P_c=\sigma\!\left(\operatorname{Resize}_{H,W}
\left[D_{\mathrm{mask}}(S,\mathcal{F},q_c)\right]\right).
\end{equation}
Two linear layers separated by GELU project $h_c$ to the sparse decoder prompt $q_c$. Mask logits are resized to image resolution before sigmoid activation.

Training uses ungated masks. At inference, fixed thresholds binarize both outputs and suppress masks for absent categories.

\noindent\textbf{Auxiliary spatial prediction.}
A separate decoder takes projections of the normal and anomalous tokens \texttt{[NOR]} and \texttt{[ANO]}~\cite{agvas} and outputs two logits per pixel. Their softmax supplies class-agnostic background and foreground supervision.

\noindent\textbf{Structured inspection description.}
An instruction-conditioned pass produces image or region descriptions. Each region description receives the predicted category and mask-derived geometry and returns the mask identifier. Open observations record an unfamiliar finding's location, visible evidence, and uncertainty for human review.

\begin{figure*}[!t]
\centering
\includegraphics[width=.96\textwidth]{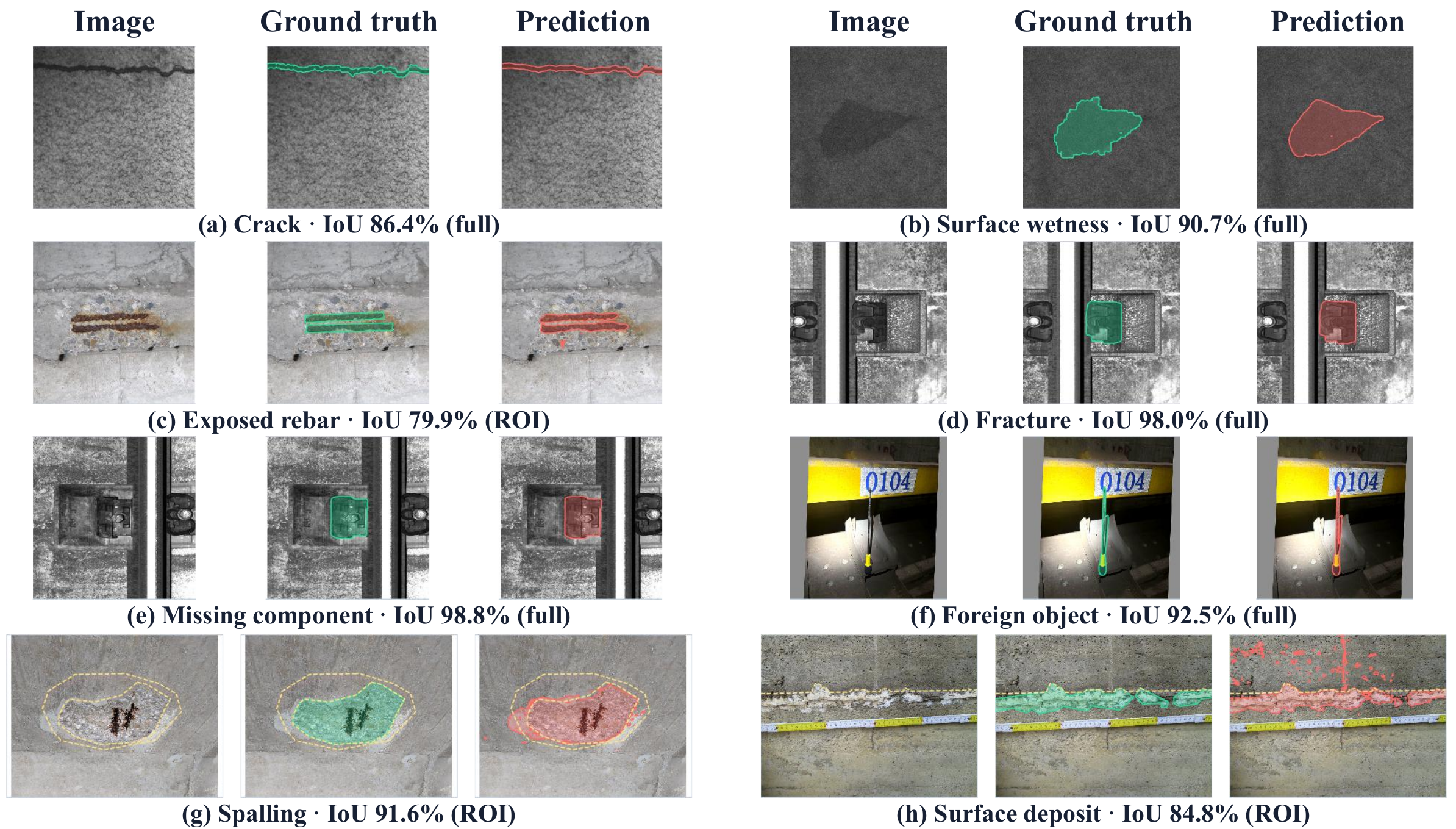}
\caption{\rmfamily Selected segmentation examples from the validation panel. Each triplet shows the image, the annotated boundary (green), and the gated prediction (coral). Yellow dashed contours delimit regions of valid annotation. The crops show local detail. IoU is computed at the original image resolution over valid pixels.}
\label{fig:qualitative}
\end{figure*}

\subsection{Joint Learning Objective}
Known image labels supervise category presence, full-frame or regional masks supervise valid pixels, and reference descriptions supervise response tokens.

\noindent\textbf{Presence loss.}
Let $a_c\in\{0,1\}$ denote a known image-level label and $\mathcal K$ the set of categories with known labels. We use
\begin{equation}
\mathcal L_{\mathrm{pres}}=
\frac{1}{\max(1,|\mathcal K|)}
\sum_{c\in\mathcal K}\operatorname{BCE}(p_c,a_c).
\end{equation}

\noindent\textbf{Mask loss.}
For category $c$, let $Y_c$ be the binary target and $V_c$ its validity map. For $n_c=\sum_xV_c(x)>0$, the valid-pixel BCE and Dice losses are
\begin{equation}
\ell_c^{\mathrm{BCE}}=
\frac{1}{n_c}\sum_xV_c(x)\operatorname{BCE}(P_c(x),Y_c(x)),
\end{equation}
\begin{equation}
\ell_c^{\mathrm{Dice}}=1-
\frac{2\sum_xV_c(x)P_c(x)Y_c(x)+\epsilon}
{\sum_xV_c(x)(P_c(x)+Y_c(x))+\epsilon},
\end{equation}
where $\epsilon=1$ smooths the Dice loss. The mask objective is
\begin{equation}
\begin{split}
\mathcal L_{\mathrm{mask}}
&=\sum_{c\in\mathcal V}\alpha_c\Bigl[\ell_c^{\mathrm{BCE}}\\
&\quad+\ind\!\left[\sum_xV_c(x)Y_c(x)>0\right]\ell_c^{\mathrm{Dice}}\Bigr],
\end{split}
\end{equation}
where $\mathcal V$ contains the categories with valid pixels. Positive targets receive Dice supervision, and reliable empty masks contribute BCE.

For full-coverage supervision, $\mathcal P\subseteq\mathcal V$ contains the known positive categories. For category-specific records, it contains the reference category. Let $\mathcal P_+=\{c\in\mathcal P\cap\mathcal K\mid a_c=1\}$. The mask coefficients are
\begin{equation}
\alpha_c=\begin{cases}
\dfrac{1}{\lvert\mathcal{P}\rvert}, & c\in\mathcal P_+,\\[3pt]
\dfrac{1}{\lvert\mathcal{V}\rvert}, & c\in\mathcal V\setminus\mathcal P_+,\\[3pt]
0, & c\notin\mathcal V.
\end{cases}
\end{equation}
These weights apply only to mask supervision and receive no further normalization.

\noindent\textbf{Auxiliary and language losses.}
Foreground is the union of reliably annotated positive regions. Background requires valid negative labels for all categories. The auxiliary loss $\mathcal L_{\mathrm{aux}}$ combines valid-pixel two-class cross-entropy with positive-target foreground Dice.

When a reference response is available, $\mathcal L_{\mathrm{text}}$ averages autoregressive cross-entropy over response tokens. The same sample retains its available visual supervision. The joint loss is
\begin{equation}
\begin{split}
\mathcal L
&=\mathcal L_{\mathrm{mask}}+\mathcal L_{\mathrm{pres}}\\
&\quad+0.2\,\mathcal L_{\mathrm{aux}}
+0.2\,\delta_{\mathrm{text}}\mathcal L_{\mathrm{text}},
\end{split}
\end{equation}
where $\delta_{\mathrm{text}}$ indicates whether a reference response is available.

Both visual encoders are frozen. Low-rank language-model updates~\cite{lora} are optimized jointly with the coupling module, task-token embeddings, presence head, prompt projections, and trainable mask decoder parameters.

\begin{table*}[!t]
\centering\footnotesize
\caption{\rmfamily Defect recognition and full-image localization on the validation set (\%).}
\label{tab:classes}
\renewcommand{\arraystretch}{1.04}
\setlength{\tabcolsep}{4pt}
\begin{tabular*}{\textwidth}{@{\extracolsep{\fill}}l*{12}{r}@{}}
\toprule
& \multicolumn{7}{c}{Recognition F1} & \multicolumn{5}{c}{Full-image gated IoU} \\
\cmidrule(lr){2-8}\cmidrule(l){9-13}
Category & DACL & Rex & SegF & Sa2VA & GLaMM & SAM~2.1 & TW & SegF & Sa2VA & GLaMM & SAM~2.1 & TW \\
\midrule
Crack & 70.97 & 42.16 & 71.50 & 78.40 & 75.10 & 66.80 & \textbf{82.83} & 25.10 & 29.40 & 27.30 & 23.50 & \textbf{33.25} \\
Surface wetness & 22.64 & 3.64 & 58.20 & 65.80 & 62.40 & 54.10 & \textbf{70.59} & 41.50 & 47.80 & 45.20 & 39.20 & \textbf{52.72} \\
Surface deposit & 58.33 & 16.51 & 75.50 & 82.60 & 79.30 & 71.20 & \textbf{87.18} & 36.80 & 41.50 & 39.40 & 34.60 & \textbf{45.91} \\
Rust & \NA & 12.80 & 68.50 & 77.20 & 73.50 & 64.90 & \textbf{83.40} & 28.40 & 32.10 & 30.50 & 26.80 & \textbf{35.59} \\
Component fracture & \NA & 21.43 & 81.40 & 89.20 & 86.10 & 78.50 & \textbf{95.24} & 64.50 & 72.40 & 69.20 & 60.80 & \textbf{79.36} \\
Missing component & \NA & 24.32 & 80.80 & 88.50 & 85.40 & 77.90 & \textbf{94.74} & 51.20 & 58.10 & 55.40 & 48.50 & \textbf{64.06} \\
Displacement & \NA & 14.08 & 79.60 & 87.90 & 84.60 & 76.40 & \textbf{93.33} & 81.50 & 89.80 & 86.10 & 77.20 & \textbf{96.66} \\
Inverted installation & \NA & 14.29 & 86.50 & 94.80 & 91.20 & 83.50 & \textbf{100.00} & 80.40 & 89.10 & 85.30 & 76.40 & \textbf{96.34} \\
Deformation & \NA & 16.90 & 85.20 & 93.60 & 89.80 & 82.10 & \textbf{100.00} & 72.80 & 81.20 & 77.50 & 68.90 & \textbf{88.61} \\
Detachment & \NA & 0.00 & 83.10 & 92.40 & 89.00 & 80.80 & \textbf{100.00} & 25.60 & 29.40 & 27.60 & 24.10 & \textbf{33.20} \\
Foreign object & \NA & 12.12 & 87.20 & 94.80 & 92.30 & 85.10 & \textbf{100.00} & 78.90 & 87.50 & 83.80 & 74.40 & \textbf{94.41} \\
\midrule
\textbf{Overall} & \NA & 16.21 & 77.95 & 85.93 & 82.61 & 74.66 & \textbf{91.57} & 43.20 & 48.60 & 46.10 & 40.40 & \textbf{53.52} \\
\bottomrule
\end{tabular*}
\par\smallskip
\begin{minipage}{0.98\textwidth}\footnotesize
Overall F1 averages eleven categories with full-image positives. Overall gated IoU averages 421 fully annotated positive image--category pairs. DACL (DACL-SegFormer) covers crack, surface wetness, and surface deposit. Rex (Rex-Omni) contributes F1 only. SegF, Sa2VA, and TW denote in-domain SegFormer, in-domain Sa2VA-8B, and TunnelWeave.
\end{minipage}
\end{table*}

\section{Experiments and Results}
\label{sec:experiments}

\subsection{Evaluation on the Validation Set}
\label{sec:validation}
The 890 validation images (Section~\ref{sec:data}) contain 1,106 positive image--category pairs. Of these, 421 have full-image masks spanning eleven categories and 685 have ROI masks spanning six. Spalling and exposed rebar have only regional masks in this split because the visual evidence for these defects can vary across a single field image. The broken edge of a spall or the outline of an exposed steel bar may be clearly visible within a cavity. Elsewhere in the frame, shadows or an oblique view can obscure the same cues, limiting the area in which a pixel-level contour can be verified. These examples come primarily from concrete inspection datasets, including dacl10k~\cite{dacl}, which labels spalling and exposed reinforcement separately where they overlap. In our evaluation, we restrict both the intersection and the union to the reviewed ROI so predictions on pixels of unknown status cannot count as false positives. Table~\ref{tab:classes} therefore compares the eleven categories with full-image positive masks. Recognition F1 uses known image-level labels. Gated IoU scores overlap on annotated pixels and assigns zero to missed positives. TunnelWeave thresholds presence and mask probabilities at 0.5.

DACL-SegFormer~\cite{dacl} supplies a baseline for crack, surface wetness, and surface deposit. Rex-Omni~\cite{rexomni} supplies an image-level recognition reference. The in-domain comparison uses the same training-image split and annotation-valid regions for SegFormer~\cite{segformer}, Sa2VA-8B~\cite{sa2va}, and TunnelWeave. The SegFormer baseline uses thirteen independent mask channels and a pooled multilabel presence head. Sa2VA-8B receives the same thirteen candidate names for every image and returns the visible classes and their masks. Masks with the same predicted category are combined by union. GLaMM~\cite{glamm} links text to segmentation masks. The SAM~2.1 baseline uses the Hiera-L mask generator~\cite{sam2} with a defect classifier. The inputs to all methods exclude image-specific target names, boxes, and points.

TunnelWeave reaches 91.57\% recognition macro-F1 across eleven categories (Table~\ref{tab:classes}). On the three DACL comparison categories, TunnelWeave reaches 80.20\% macro-F1 and 38.10\% gated IoU, compared with 50.65\% and 26.40\% for DACL-SegFormer. In-domain SegFormer reaches 68.40\% macro-F1 on these categories. Across all 1,106 positive pairs, mean gated IoU is 32.61\% for SegFormer, 36.52\% for Sa2VA-8B, and 40.10\% for TunnelWeave. Fig.~\ref{fig:qualitative} shows TunnelWeave predictions for selected examples.

\begin{table}[!ht]
\centering\footnotesize
\caption{\rmfamily Presence-gated IoU within annotated regions of interest on the validation set (\%).}
\label{tab:roi}
\renewcommand{\arraystretch}{1.07}
\setlength{\tabcolsep}{3pt}
\begin{tabular*}{\columnwidth}{@{\extracolsep{\fill}}lrrr@{}}
\toprule
Category & SegFormer & Sa2VA-8B & TunnelWeave \\
\midrule
Crack & 11.20 & 13.10 & \textbf{14.94} \\
Surface wetness & 28.40 & 31.90 & \textbf{34.78} \\
Spalling & 23.60 & 26.20 & \textbf{28.85} \\
Surface deposit & 22.50 & 25.10 & \textbf{27.76} \\
Rust & 29.10 & 32.40 & \textbf{35.59} \\
Exposed rebar & 34.80 & 38.50 & \textbf{41.99} \\
\midrule
\textbf{Overall} & 26.10 & 29.10 & \textbf{31.86} \\
\bottomrule
\end{tabular*}
\end{table}

Table~\ref{tab:roi} reports localization within the reviewed regions for six categories. Across the 685 ROI-annotated positive image--category pairs, TunnelWeave reaches 31.86\% mean gated IoU, 2.76 percentage points above Sa2VA-8B and 5.76 points above SegFormer. TunnelWeave scores highest among the three methods in all six categories. On spalling and exposed rebar, the two categories evaluated only within ROIs, it reaches 28.85\% and 41.99\%, respectively.

\subsection{Real-World Evaluation on Images from Operating Railway Tunnels}
Our team acquired 134 images along the sections accessible during inspections of operating railway tunnels. Uneven lighting, surface grime, and adjacent fixtures affected the appearance of linings and mounted components. The seven field categories cover lining defects, fastener abnormalities, intrusive objects, and detached supports. We applied the validation checkpoint and its 0.5 presence threshold without field-specific fine-tuning or recalibration.

\begin{table}[!t]
\centering\small
\caption{\rmfamily Image-level recognition results on the collected tunnel images (\%).}
\label{tab:collection-f1}
\begin{tabular}{lr}
\toprule Category & F1 \\
\midrule
Fastener fracture & 83.33 \\
Missing fastener & 84.44 \\
Intruding foreign object & \textbf{94.29} \\
Detached pipe support & 88.89 \\
Segment spalling / material loss & 67.62 \\
Crack & 77.06 \\
Water leakage & 77.37 \\
\midrule
\textbf{Macro-F1} & \textbf{81.86} \\
\bottomrule
\end{tabular}
\end{table}

Field recognition macro-F1 reaches 81.86\%. Intrusive foreign objects yield the highest F1 (94.29\%), and segment spalling or material loss the lowest (67.62\%). Table~\ref{tab:collection-f1} gives the seven category scores.

\subsection{Ablation Studies}
The ablation protocol uses the complete training schedule for each configuration. Shared weights start from the same initialization, and the image order, optimizer schedule, and final checkpoint rule are fixed across runs. Table~\ref{tab:ablations} reports macro-F1 on ten categories (rust excluded) and mask IoU on all positive image--class pairs. Raw IoU uses the mask before the presence decision. Gated IoU assigns zero to a missed category.

\begin{table}[!t]
\centering\footnotesize
\caption{\rmfamily Ablations under the full training schedule (\%). Macro-F1 excludes rust.}
\label{tab:ablations}
\setlength{\tabcolsep}{3.3pt}
\renewcommand{\arraystretch}{1.08}
\begin{tabular}{@{}lrrr@{}}
\toprule
Configuration & Macro-F1 & Raw IoU & Gated IoU \\
\midrule
Full model & \textbf{92.39} & \textbf{43.65} & \textbf{40.10} \\
Without aligned spatial tokens & 88.15 & 37.80 & 33.90 \\
Without coordinate channels & 90.20 & 40.50 & 36.85 \\
Learned visual queries & 76.40 & 35.20 & 26.80 \\
Without instruction loss & 84.70 & 41.10 & 33.40 \\
\bottomrule
\end{tabular}
\end{table}

\begin{table*}[!t]
\begingroup
\centering\footnotesize
\caption{\rmfamily Evaluation of image-level structured descriptions (\%).}
\label{tab:structured-descriptions}
\setlength{\tabcolsep}{2.7pt}
\renewcommand{\arraystretch}{1.08}
\begin{tabular*}{\textwidth}{@{}l@{\extracolsep{\fill}}ccc@{}}
\toprule
Reporting model & Schema validity & Defect--location micro-F1 & Evidence-supported reports \\
\midrule
Qwen3.5-9B (base) & 81.25 & 38.40 & 44.50 \\
Sa2VA-8B (in-domain) & 96.48 & 74.20 & 76.85 \\
TunnelWeave & \textbf{99.61} & \textbf{85.60} & \textbf{89.45} \\
\bottomrule
\end{tabular*}\par
\endgroup\medskip
\centering
\makeatletter\def\@captype{figure}\makeatother
\includegraphics[width=\textwidth]{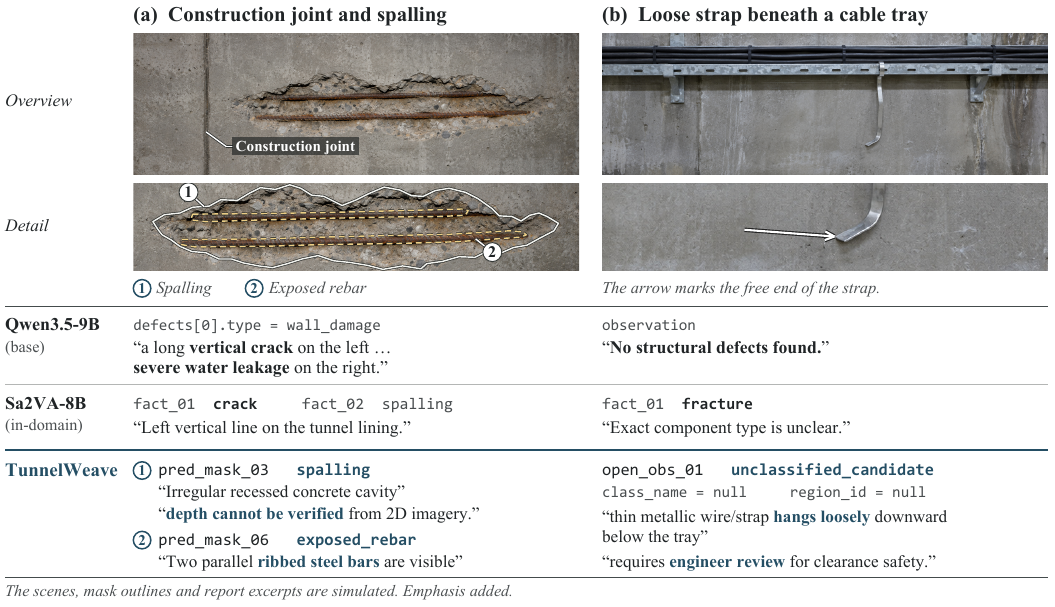}
\caption{\rmfamily Illustrative reporting cases. The scenes and mask contours are simulated, and the excerpts in all three model rows are author-written examples. (a) Separate region identifiers link spalling and exposed rebar to the same cavity beside a construction joint. (b) An open observation records a loose strap beneath a cable tray with the class and region fields unset.}
\label{fig:reporting-cases}
\end{table*}

\paragraph{Semantic--spatial coupling}
Removing the aligned spatial tokens $\widetilde{Z}$ leaves the original visual tokens $Z$ in the language-model input and preserves the segmentation encoder's direct connection to the mask decoder. A second control retains the aligned tokens and cross-attention but sets both normalized coordinate channels $U_v$ and $U_s$ to zero. The two controls separate the contribution of spatial-token injection from that of explicit coordinates.

\paragraph{Class representations and instruction supervision}
The learned-query control replaces the language-model states supplied to the visual prediction heads with image-conditioned queries and retains the description loss. The instruction-loss control sets the response-token cross-entropy weight to zero and preserves the same images, class labels, valid masks, and prediction heads.

\subsection{Evaluation of Structured Descriptions}

Table~\ref{tab:structured-descriptions} compares the image-level reports generated by three models. The evaluation protocol uses images held out from all in-domain training, including instruction tuning. Each model receives the same image, defect vocabulary, and reporting prompt. For scoring, experts inventory every visible in-vocabulary defect and record its location on the affected component or within the image.

\emph{Schema validity} is the percentage of raw outputs that parse as JSON and satisfy the required fields and types. \emph{Defect--location F1} matches findings one to one within each image. A match requires agreement on both the defect category and its location under a fixed list of equivalent terms. We pool the matched, spurious, and missed findings across images to compute micro-F1. An invalid output contributes an empty prediction set.

\emph{Evidence-supported reports} is the percentage of all outputs that pass visual review. A valid report passes if each finding cites at least one visible detail and the image supports every factual claim. A valid report with no findings passes only when the expert inventory is empty and the report makes no unsupported claim. The protocol calls for two domain experts to review reports independently with model identities hidden and resolve disagreements by consensus. Fig.~\ref{fig:reporting-cases} illustrates the distinction between region-linked reporting and open observation.

\section{Discussion}
The experimental and ablation results substantiate our core architectural hypothesis that resolving visual ambiguity in tunnel inspection benefits from tight synergy between semantic reasoning and explicit spatial geometry. As shown in Table~\ref{tab:ablations}, removing the coordinate-aligned spatial tokens ($\widetilde{Z}$) or zeroing out the normalized coordinate channels degrades both recognition macro-F1 and presence-gated IoU. These results indicate that injecting high-resolution geometric cues prior to language-model processing improves category inference. The gains extend to visually ambiguous surface defects. Compared with in-domain SegFormer, TunnelWeave improves recognition F1 by 11.33 percentage points on cracks and 12.39 percentage points on surface wetness (Table~\ref{tab:classes}). In the ten-class ablation, omitting instruction supervision reduces macro-F1 from 92.39\% to 84.70\%, a drop of 7.69 percentage points. These trends are consistent with domain-specific language supervision supplying structural context when cracks resemble construction joints or surface stains. Localization accuracy also varies with defect morphology. Displacement achieves 96.66\% full-image gated IoU, whereas thin cracks yield 33.25\%. Even a small lateral shift can substantially reduce pixel overlap along a slender boundary.

Beyond benchmark accuracy, TunnelWeave shows potential for practical deployment and human-in-the-loop auditing. Applying the fixed validation checkpoint and threshold directly to 134 operating-tunnel field images yields 81.86\% macro-F1 without scene-specific adaptation (Table~\ref{tab:collection-f1}). In the separate reporting evaluation, 99.61\% of generated reports adhere to the structured schema and 89.45\% pass blinded expert review for visual factuality (Table~\ref{tab:structured-descriptions}). Anchoring region descriptions to predicted mask identifiers lets an engineer check a claim against its location. For example, a visible gap beneath a support plate indicates local separation, while its load-bearing condition requires further inspection. Open observations record unfamiliar findings and diagnostic uncertainty for engineer review. Future work will focus on boundary-aware losses for slender cracks and extend the framework to multi-frame inspection videos, where tracking across viewpoints may resolve local ambiguities caused by underground glare or occlusion.

\FloatBarrier
\section{Conclusion}
We presented TunnelWeave, a prompt-free multimodal framework that unifies multi-label defect recognition, pixel-level boundary grounding, and verifiable engineering reporting for autonomous tunnel inspection. Through pre-LM coordinate-aware semantic--spatial coupling, shared class-query states, and validity-masked joint training over 8,889 harmonized images and 1,740 expert-reviewed TunnelInstruct pairs, TunnelWeave effectively overcomes cross-tunnel visual ambiguity and annotation fragmentation. Extensive evaluations demonstrate strong performance across benchmarks and field evaluations---achieving 91.57\% validation macro-F1 over eleven categories, 53.52\% full-image gated IoU, 81.86\% zero-adaptation field macro-F1 on operating-tunnel imagery, and 89.45\% expert-verified visual factuality in structured reporting---offering a scalable and trustworthy foundation for intelligent rail infrastructure maintenance.

\bibliographystyle{IEEEtran}
\bibliography{references}
\end{document}